\PassOptionsToPackage{table,xcdraw,dvipsnames}{xcolor}
\documentclass[letterpaper]{article} 
\usepackage{aaai2027}  
\usepackage{times}  
\usepackage{helvet}  
\usepackage{courier}  
\usepackage[hyphens]{url}  
\usepackage{graphicx} 
\usepackage{natbib}  
\usepackage{caption} 
\usepackage{amsthm}

\usepackage[table,xcdraw]{xcolor}

\usepackage{algorithm}
\usepackage{algorithmic}

\usepackage{newfloat}
\usepackage{listings}
\DeclareCaptionStyle{ruled}{labelfont=normalfont,labelsep=colon,strut=off} 
\floatstyle{ruled}
\newfloat{listing}{tb}{lst}{}
\floatname{listing}{Listing}
\usepackage{color}
\usepackage{xcolor}         
\usepackage{float} 
\usepackage{multicol}

\usepackage{booktabs}       
\usepackage{amsfonts}       
\usepackage{nicefrac}       
\usepackage{microtype}      
\usepackage{makecell}
\usepackage{amsthm}
\usepackage{bm}
\usepackage[table,xcdraw]{xcolor}
\usepackage{colortbl}
\usepackage{amsmath}
\usepackage{amssymb}
\usepackage{cleveref}
\usepackage{multirow}
\usepackage{subfig}
\usepackage{enumitem}
\usepackage{bbding}
\usepackage{subcaption}
\usepackage{diagbox}
\usepackage{etoolbox}
\makeatletter
\AfterEndEnvironment{algorithm}{\let\@algcomment\relax}
\AtEndEnvironment{algorithm}{\kern2pt\hrule\relax\vskip3pt\@algcomment}
\let\@algcomment\relax
\newcommand\algcomment[1]{\def\@algcomment{\footnotesize#1}}
\renewcommand\fs@ruled{\def\@fs@cfont{\bfseries}\let\@fs@capt\floatc@ruled
  \def\@fs@pre{\hrule height.8pt depth0pt \kern2pt}%
  \def\@fs@post{}%
  \def\@fs@mid{\kern2pt\hrule\kern2pt}%
  \let\@fs@iftopcapt\iftrue}
\makeatother
\renewcommand{\paragraph}[1]{\medskip\noindent\textbf{#1.~}}

\newcommand{\modelname}{MIGPruner}

\title{MIGPruner: Exploring Adaptive Visual Token Allocation via\\ Marginal Information Gain for Efficient MLLMs}
\author {
    Liupeng Li\textsuperscript{\rm 1,2},
    Zhongbo Cao\textsuperscript{\rm 1},
    Zhenyu Lu\textsuperscript{\rm 2,3},
    Haoqian Kang\textsuperscript{\rm 1},\\
    Ke Chen\textsuperscript{\rm 2},
    Jinpeng Wang\textsuperscript{\rm 1}\corresponding,
    Yaowei Wang\textsuperscript{\rm 1,2}\corresponding
}
\affiliations {
    \textsuperscript{\rm 1}Harbin Institute of Technology, Shenzhen, China\\
    \textsuperscript{\rm 2}Peng Cheng Laboratory, Shenzhen, China\\
    \textsuperscript{\rm 3}Shenzhen Institutes of Advanced Technology, Chinese Academy of Sciences, Shenzhen, China\\
    25b951045@stu.hit.edu.cn, wangjp26@gmail.com, wangyaowei@hit.edu.cn
}
\usepackage{bibentry}
\begin{document}
\maketitle
\begin{abstract}
Multimodal large language models (MLLMs) encode images into hundreds or thousands of visual tokens, incurring substantial computational and memory overhead.
Pruning visual tokens before the LLM reduces cost across the entire language backbone, yet static budgets struggle with varying visual complexity, and aggressive early pruning risks discarding task-relevant evidence.
Conversely, pruning in shallow LLM layers can leverage textual context, but remains unreliable when cross-modal semantics are still insufficient and attention scores suffer from positional bias.
To address these limitations, we propose \modelname{}, a training-free progressive visual token pruning framework guided by marginal information gain.
Before the LLM, Visual Marginal Information Gain (VMIG) partitions tokens into salient and non-salient pools and scores candidates by jointly accounting for saliency and marginal information gain relative to the selected set, using residual-gain stopping to adaptively determine both the sample-level token budget and pool allocation.
Inside the LLM, Semantic Emergence Gain (SEG) combines cross-layer attention increases with absolute attention relevance at a semantic-emergence layer, enabling task-aware pruning with attenuated positional effects. The resulting scores are further reused at a deeper layer for additional contraction without extra importance estimation.
Experiments on three representative MLLMs and six benchmarks demonstrate consistent advantages across compression settings.
\modelname{} retains $96.1\%$ of the unpruned average performance with only 32 visual tokens on LLaVA-1.5-7B, while retaining 160 tokens on LLaVA-NeXT-7B reduces latency and TFLOPs by $38.4\%$ and $83.4\%$, respectively.
\end{abstract}
\begin{links}
\link{Code}{https://github.com/liliupeng28/MIGPruner}
\end{links}
\section{Introduction}
\label{sec: introduction}
\begin{figure}[t]
    \centering
    \includegraphics[width=\linewidth]{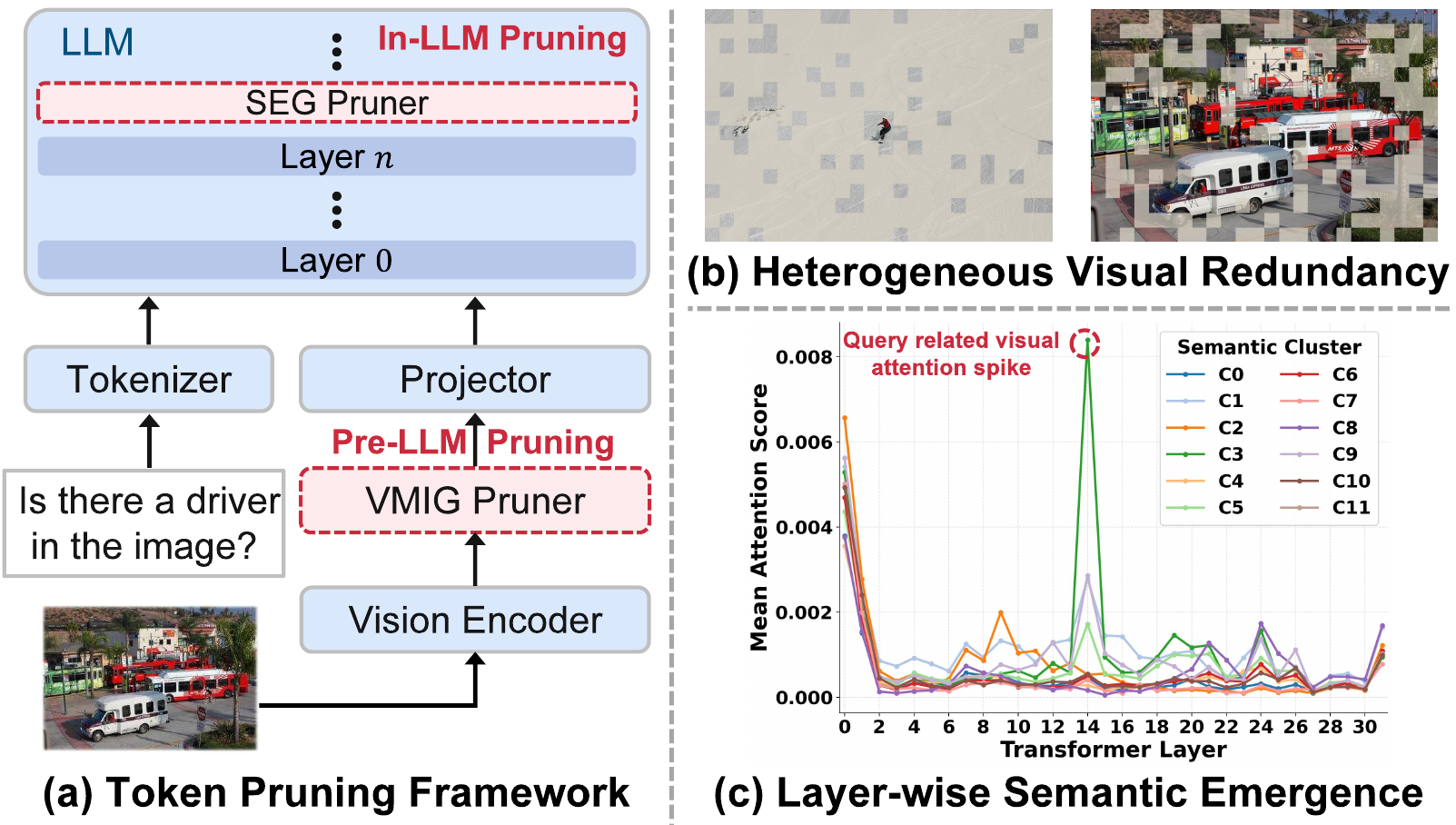}
    \caption{Motivation of \modelname{}. (a) VMIG removes intrinsic visual redundancy before the LLM, while SEG removes task-irrelevant evidence after semantic emergence. (b) Visual redundancy varies across images, requiring sample-adaptive token budgets. (c) Query-relevant semantics become distinguishable at a characteristic intermediate layer, suggesting emergence-aware pruning with reduced positional effects.}
    \label{fig:teaser}
\end{figure}

Multimodal Large Language Models (MLLMs) have achieved strong performance across visual question answering and document understanding by jointly processing textual instructions with hundreds or thousands of visual tokens.
Although dense visual sequences preserve fine-grained evidence, they substantially increase prefill latency, attention computation, and KV-cache memory.
Visual token pruning~\cite{vtp_2026_review} has therefore emerged as a practical solution for efficient MLLM inference.

Existing methods~\cite{scope_2026,pyramiddrop_2024} prune visual tokens either before or within the LLM, creating a trade-off between computational efficiency and semantic reliability.
Pre-LLM pruning~\cite{wang2025folder, visiontrim_2026, agilepruner_2026} reduces computation across all LLM layers, yet static budgets ignore variations in visual complexity while task relevance is not yet fully observable from visual features alone. Aggressive early pruning can thus irreversibly discard evidence needed later.
In-LLM pruning~\cite{fastv_2024,dart_2025} can leverage query-conditioned attention, but is often applied in shallow layers to maximize savings, where cross-modal semantics remain underdeveloped and last-token attention suffers from positional bias.
Delaying pruning yields cleaner semantic signals, but leaves much of the early prefill cost intact.
Consequently, Pre-LLM and In-LLM pruning play complementary roles: the former should remove intrinsic visual redundancy, whereas the latter should refine retained tokens once task semantics are sufficiently formed.

Recent dual-stage methods~\cite{duetvlm_2026,visiontrim_2026,posprune_2026, vscan_2026} support pairing early visual compaction with later semantic refinement.
However, two questions remain underexplored: \emph{how many visual tokens should be retained before the LLM}, and \emph{when should task-aware pruning occur inside the LLM}?
Our observations in~\Cref{fig:teaser} offer clear guidance.
First, visual redundancy varies markedly across images, indicating that the Pre-LLM budget should adapt to each input.
Second, query-relevant semantic groups remain poorly separated in shallow layers but show a sharp attention surge at a characteristic intermediate depth. Although different queries highlight different regions, this emergence occurs at a similar depth in our observations, providing a practical basis for choosing the pruning layer.

Motivated by these findings, we propose \modelname{}, a training-free progressive pruning framework guided by marginal information gain.
Before the LLM, \textbf{Visual Marginal Information Gain (VMIG)} partitions visual tokens into salient and non-salient pools and scores candidates by jointly considering visual saliency and marginal information gain relative to the selected set.
Independent residual-gain stopping in each pool adaptively determines both the sample-level token count and pool allocation.
Inside the LLM, \textbf{Semantic Emergence Gain (SEG)} re-evaluates the retained tokens once task-conditioned evidence becomes distinguishable, selectively reconstructing last-token-to-visual attention at a reference layer and a semantic-emergence layer without materializing full attention maps.
SEG combines cross-layer relevance gains with absolute relevance at the emergence layer, highlighting newly formed semantic evidence while mitigating layer-persistent positional effects.
Tokens are ranked by SEG for top-$K$ pruning, and their scores are reused at a deeper layer for further contraction without additional importance estimation.
In this way, VMIG builds a compact visual support set, while SEG refines it into a query-relevant subset as richer multimodal evidence emerges.
Evaluations on LLaVA-1.5-7B~\cite{llava_2023}, LLaVA-NeXT-7B~\cite{llavanext_2024}, and Qwen2.5-VL-7B~\cite{qwen_2025} across six benchmarks show that \modelname{} consistently outperforms strong baselines, with wider margins under tight token budgets.

Our main contributions are summarized as follows:
\begin{itemize}
    \item We empirically characterize heterogeneous visual redundancy before the LLM and query-conditioned semantic emergence at an intermediate depth within the LLM.

    \item We propose \modelname{}, a training-free progressive framework pairing adaptive VMIG for visual redundancy reduction with SEG for emergence-aware semantic pruning under attenuated positional bias.

    \item Extensive experiments on three representative MLLMs and six benchmarks demonstrate the effectiveness and generalizability of \modelname{}, particularly under aggressive compression.
\end{itemize}
\section{Related Work}
\label{sec:related_work}

\subsection{Multimodal Large Language Models}
Multimodal Large Language Models (MLLMs)~\cite{lu2026hierkv, li26cvsearch, CoPRS_2026} project dense patch-level features from a pretrained vision encoder into a large language model for joint multimodal inference.
Although higher image resolutions and longer visual sequences improve fine-grained perception~\citep{SegCompass_2026}, they also increase attention computation, prefill latency, and KV-cache memory.
Efficiency-oriented approaches include learned visual resamplers~\cite{blip_2023}, compact projectors~\cite{tokenpacker_2025}, and token-reduction modules~\cite{song2026evocomp, zeng2024visual, wei2024litetrack, AGS_2026}, which generally require architectural modifications or additional training.
By contrast, training-free visual token pruning directly removes or merges redundant tokens from pretrained MLLMs, offering a flexible plug-and-play alternative.

\subsection{Visual Token Pruning}
To alleviate the computational burden of dense visual sequences, visual token pruning has become a prominent research direction.
Depending on where pruning takes place, existing methods can be broadly grouped into two paradigms.

\textbf{Pre-LLM Pruning} methods shorten the visual sequence before it enters the language backbone, reducing computation across all LLM layers.
Representative approaches rely on attention signals (e.g., LLaVA-PruMerge~\cite{llavaprumerge_2025} and VisionZip~\cite{visionzip_2025}), spatial diversity (e.g., DivPrune~\cite{divprune_2025}), or information coverage (e.g., MMTok~\cite{mmtok_2025}, CDPruner~\cite{zhang2026cdpruner}, and PRUNESID~\cite{PRUNESID_2026}) to rank and select informative tokens.
However, pruning before sufficient cross-modal interaction risks discarding task-relevant evidence, while predefined ratios or static budgets fail to account for input-dependent visual redundancy.

\textbf{In-LLM Pruning} methods prune after visual and textual tokens begin interacting inside the language model, allowing task-conditioned context to guide token reduction.
FastV~\cite{fastv_2024}, SparseVLM~\cite{sparsevlm_2024}, and PyramidDrop~\cite{pyramiddrop_2024} prune low-attention tokens across decoder layers, while more recent works incorporate redundancy suppression (e.g., DART~\cite{dart_2025}) or cross-layer token dynamics (e.g., V$^2$Drop~\cite{v2drop_2025}).
Even so, token relevance is typically measured from absolute importance at a single pruning stage, leaving newly developed query-conditioned evidence relative to an earlier layer underexplored.
Moreover, retaining dense visual tokens through early LLM layers leaves much of the prefill computation unreduced.

Recent dual-stage methods (e.g., DUET-VLM~\cite{duetvlm_2026}, VScan~\cite{vscan_2026}) combine early visual compaction with later semantic refinement.
However, they often chain separate pruners under fixed schedules with limited coordination across stages, so their decoupled criteria neither adaptively stop early pruning nor capture how token utility shifts as semantics emerge.
In contrast, \modelname{} coordinates both stages progressively, using VMIG with residual-gain stopping before the LLM to curb visual redundancy, and SEG after semantic emergence to refine query-relevant tokens.

\section{Empirical Motivation}
\label{sec:motivation}
We conduct preliminary studies on LLaVA-1.5-7B to examine two properties underlying visual token pruning: \emph{(i) heterogeneous visual redundancy} across visual tokens and \emph{(ii) query-conditioned semantic emergence} across LLM layers. These observations motivate the designs of VMIG and SEG, respectively.

\subsection{Spatial Heterogeneity in Visual Redundancy}
\label{subsec:token redundancy}
\begin{figure}[t]
    \centering
    \includegraphics[width=0.95\linewidth]{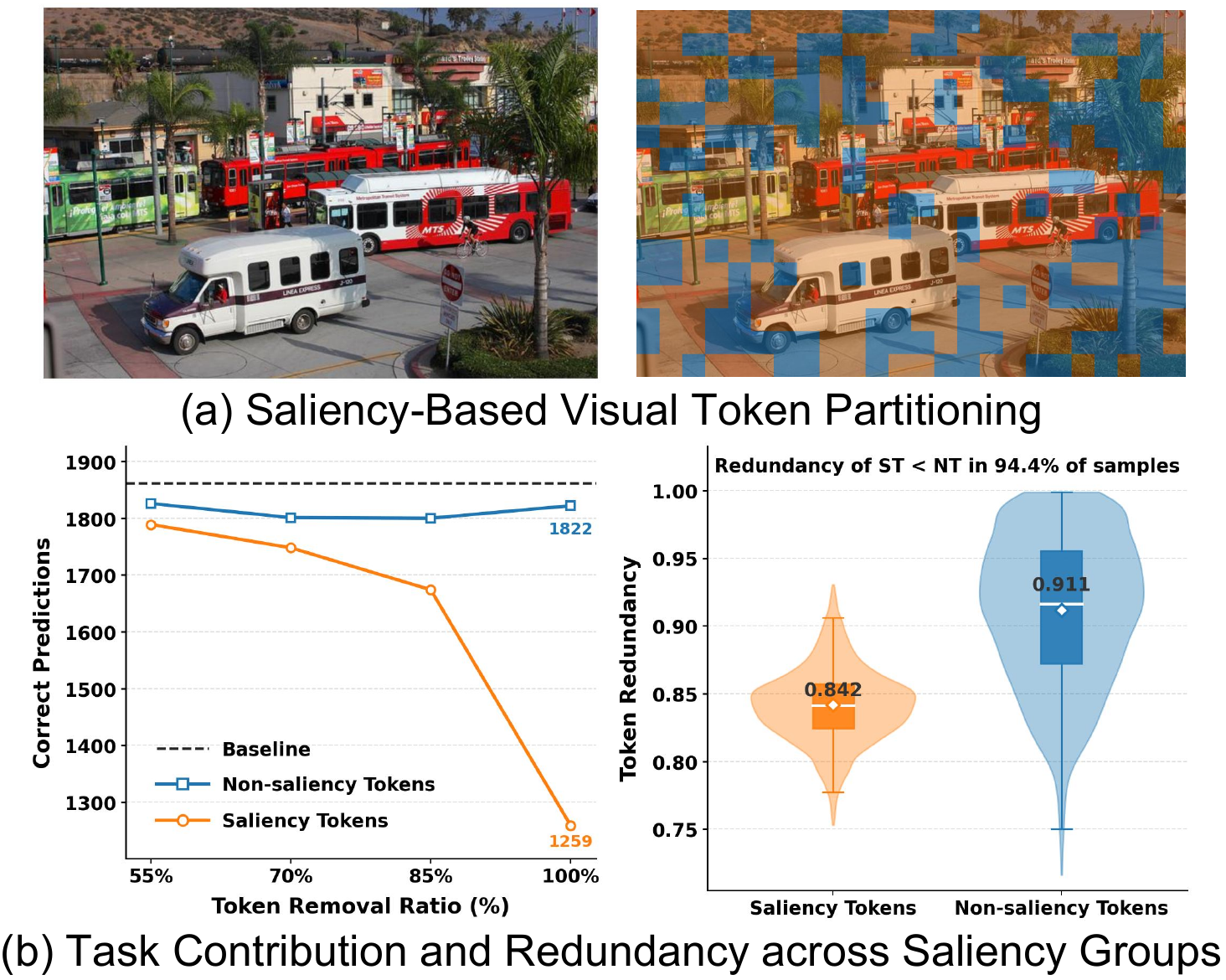}
    \caption{Spatial heterogeneity of visual redundancy. (a) Saliency-quantile partitioning separates salient object regions from less salient context. (b) On the MME benchmark, non-salient tokens contribute less to performance and exhibit higher intra-group redundancy.}
    \label{fig:token redundancy}
\end{figure}

Prior works~\cite{rethinking_2026, right_benchmark_2026} typically apply a uniform pruning criterion to all visual tokens, overlooking substantial redundancy differences across images and spatial regions.
We hypothesize that lightweight saliency signals can separate token groups with distinct task contributions and redundancy profiles. Specifically, we use CLS-to-patch attention from the vision encoder to partition tokens by saliency quantiles into Salient and Non-salient Groups. As illustrated in~\Cref{fig:token redundancy}(a), salient tokens tend to cover key objects, whereas non-salient tokens mainly capture surrounding context. We evaluate the two groups on the MME benchmark~\cite{mme_2026} by independently varying their removal ratios from $55\%$ to $100\%$. As shown in~\Cref{fig:token redundancy}(b), removing non-salient tokens causes substantially less performance drop than removing salient tokens. Moreover, non-salient tokens exhibit higher intra-group feature redundancy across most samples. Together, these findings reveal heterogeneous task contribution and redundancy across token groups, motivating separate selection and stopping criteria.

\subsection{Layer-wise Semantic Emergence}
\label{subsec:semantic emergence}
\begin{figure}[t]
    \centering
    \includegraphics[width=0.95\linewidth]{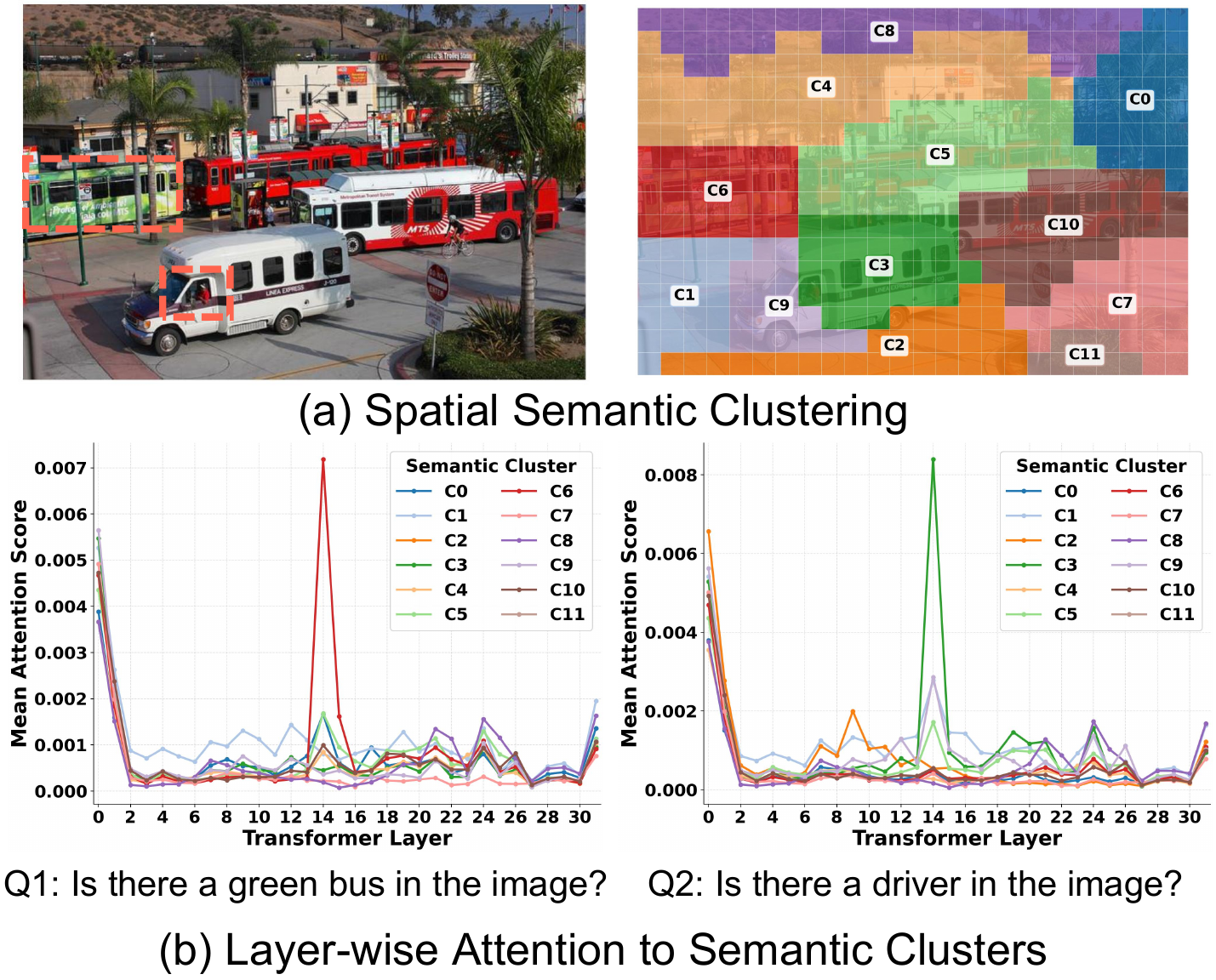}
    \caption{Layer-wise semantic emergence. Different queries activate different semantic clusters, while the strongest attention separation emerges around a similar intermediate layer.}
    \label{fig:semantic emergence}
\end{figure}
A key question for In-LLM pruning is \emph{when} task-relevant visual evidence becomes sufficiently distinguishable. Existing methods~\cite{pyramiddrop_2024} commonly prune at fixed layers or schedule retention ratios heuristically across depth, without explicitly grounding the pruning point in semantic emergence. To examine this behavior, we group tokens into spatially constrained semantic clusters and track their mean last-token-to-visual attention across LLM layers during prefill.
As shown in~\Cref{fig:semantic emergence}, semantic clusters show similar responses in shallow layers but become clearly separated around Layer 14. For the query about the \emph{green bus}, cluster C6, covering the bus region, receives the strongest response. When the query shifts to the \emph{driver}, the dominant response moves to cluster C3, covering the relevant vehicle region. Thus, different queries activate different visual evidence, whereas strong semantic separation emerges at a similar depth. These observations show that \emph{what} evidence is relevant is query-dependent, whereas \emph{when} it becomes distinguishable is consistent. We therefore anchor pruning at the semantic-emergence layer and measure newly emerged relevance across layers, rather than relying solely on fixed-layer attention. Quantitative analysis of emergence-layer stability is reported in the Appendix.
\section{Methodology}
\label{sec:method}

\begin{figure*}[t]
    \centering
    \includegraphics[width=0.95\textwidth]{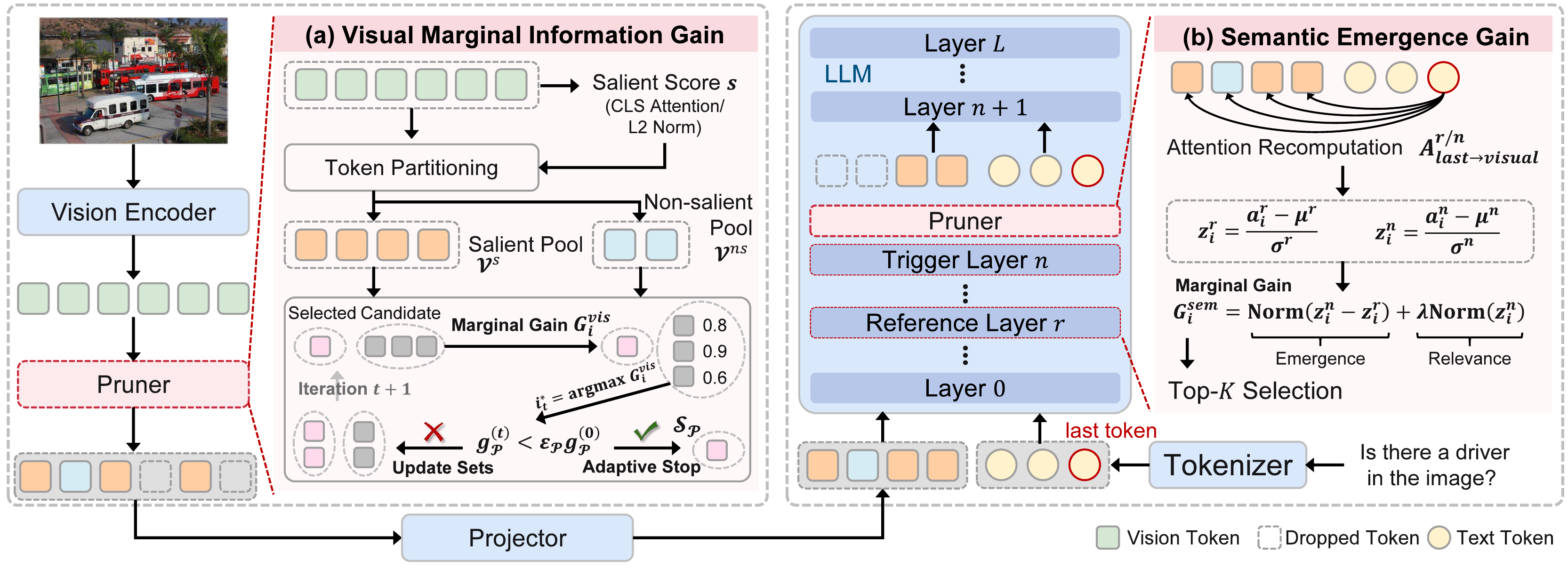}
    \caption{Overview of \modelname{}. (a) VMIG partitions visual tokens into salient and non-salient pools and performs independent marginal-gain selection with adaptive stopping. (b) SEG measures cross-layer semantic emergence and absolute relevance at a semantic-emergence layer for task-aware pruning, and retains the Top-$K$ tokens for subsequent LLM layers.}
    \label{fig:framework}
\end{figure*}

\subsection{Problem Formulation and Method Overview}
\label{subsec:overview}
Given an image $X$ and a textual query $Q$, a vision encoder encodes $X$ into visual tokens
$\mathcal{V}=\{v_i\}_{i=1}^{N}$, which are projected into the LLM together with textual tokens.
Before the LLM, visual redundancy varies across both images and token groups, making a uniform retention budget prone to under-pruning simple inputs or over-compressing information-rich ones. Inside the LLM, cross-modal interaction reveals query-conditioned relevance unavailable from visual features alone, whereas postponing all pruning leaves substantial prefill computation unreduced.

To address these challenges, \modelname{} progressively evaluates token utility as richer evidence becomes available. As shown in~\Cref{fig:framework}, \textbf{Visual Marginal Information Gain (VMIG)} removes intrinsic visual redundancy before the LLM. It evaluates salient and non-salient pools separately and stops selection when residual marginal gains become negligible, adaptively determining both the retained token count and its pool allocation.
Inside the LLM, \textbf{Semantic Emergence Gain (SEG)} measures the shift in last-token-to-visual attention from a reference layer to a semantic-emergence layer, along with the absolute relevance at the latter.
Tokens are ranked by SEG for top-$K$ pruning, and these scores are reused at a deeper layer for further contraction without re-estimation.

\subsection{Visual Marginal Information Gain} \label{sec:VMIG}
\paragraph{Heterogeneous Token Partition}
Visual tokens exhibit distinct task contributions and redundancy characteristics.
For each token $v_i$, we compute a saliency score $s_i$ from the vision encoder.
For models exposing CLS attention, we set
\begin{equation}
s_i=\sum_{h=1}^{H}A_{\mathrm{CLS},i}^{h},
\end{equation}
where $A_{\mathrm{CLS},i}^{h}$ denotes the CLS-to-patch attention in head $h$.
When CLS attention is unavailable, we use the feature $L_2$ norm as a surrogate.
Given a salient ratio $\rho$, tokens above the $(1-\rho)$-quantile of saliency scores form the salient pool $\mathcal{V}^{s}$, while the remaining tokens form the non-salient pool $\mathcal{V}^{ns}$.
The two pools are processed independently to account for their differing redundancy profiles.

\paragraph{Visual Marginal Information Gain}
Saliency captures standalone importance but not whether a token's information is already covered by the selected set.
For each pool $\mathcal{P}\in\{\mathcal{V}^{s},\mathcal{V}^{ns}\}$ containing $M$ tokens, we normalize token features and define the conditional affinity
\begin{equation}
p(v_j\mid v_i)
=
\frac{
\exp(\hat{v}_i^{\top}\hat{v}_j/\tau)
}{
\sum_{k=1}^{M}\exp(\hat{v}_i^{\top}\hat{v}_k/\tau)
},
\end{equation}
where $\hat{v}_i=v_i/\|v_i\|_2$ and $\tau$ is a temperature parameter.
Assuming a uniform marginal prior within each pool, we define the PMI-inspired pairwise dependency~\cite{pmi_1990} as
\begin{equation}
I_{ij}=\log p(v_j\mid v_i)+\log M.
\end{equation}

Given the selected set $\mathcal{S}$, the redundancy of a candidate $v_i$ is measured by its strongest dependency with any retained token:
\begin{equation}
R_i(\mathcal{S})
=
\max_{v_j\in\mathcal{S}} I_{ij}.
\end{equation}
Its visual marginal information gain is then
\begin{equation}
G_i^{\mathrm{vis}}
=
s_i\exp\left[-R_i(\mathcal{S})\right].
\label{eq:vmig}
\end{equation}
The saliency factor favors informative tokens, while the exponential term suppresses candidates already well represented by $\mathcal{S}$.
VMIG iteratively selects the highest-$G_i^{\mathrm{vis}}$ candidate and updates redundancy with respect to the expanded set.

\paragraph{Adaptive Marginal-Gain Stopping}
Rather than enforcing a fixed retention size, VMIG terminates selection based on remaining marginal gain.
For pool $\mathcal{P}$ at iteration $t$, let
\begin{equation}
i_t^{*}
=
\arg\max_{v_i\in\mathcal{P}\setminus\mathcal{S}_{\mathcal{P}}^{(t)}}
G_i^{\mathrm{vis}},
\qquad
g_{\mathcal{P}}^{(t)}
=
G_{i_t^{*}}^{\mathrm{vis}}.
\end{equation}
At initialization ($t=0$, $\mathcal{S}_{\mathcal{P}}^{(0)}=\emptyset$), we start from the highest-saliency token in $\mathcal{P}$ with initial gain $g_{\mathcal{P}}^{(0)}$ equal to its saliency score. Selection stops when
\begin{equation}
g_{\mathcal{P}}^{(t)}
<
\epsilon_{\mathcal{P}}g_{\mathcal{P}}^{(0)},
\label{eq:adaptive_stop}
\end{equation}
where $\epsilon_{\mathcal{P}}$ controls the tolerated residual gain.
Otherwise, $v_{i_t^{*}}$ is added to the selected set and the redundancy statistics are updated.
Applying this rule independently to both pools yields $K_1=|\mathcal{S}^{s}|+|\mathcal{S}^{ns}|$ retained tokens, so both $K_1$ and its split across pools adapt to the input's visual information.

\subsection{Semantic Emergence Gain} \label{sec:SEG}
\paragraph{Cross-layer Semantic Relevance}
Although VMIG reduces visual redundancy, its selection remains primarily vision-driven. As visual and textual tokens interact inside the LLM, task-relevant evidence becomes increasingly distinguishable. SEG captures this shift between a reference layer $r$ and a semantic-emergence layer $n$.

Materializing full attention maps can interfere with memory-efficient kernels such as FlashAttention~\cite{flashattention_2024}.
We therefore keep the original efficient attention path and selectively reconstruct only the attention from the last prompt token to the retained visual tokens at layers $r$ and $n$ (normalized over all preceding tokens in the sequence).
For token $v_i$, its relevance at layer $l\in\{r,n\}$ is
\begin{equation}
a_i^{l}
=
\frac{1}{H}
\sum_{h=1}^{H}
A_{\mathrm{last},i}^{l,h},
\end{equation}
where $A_{\mathrm{last},i}^{l,h}$ denotes the reconstructed attention in head $h$. This requires only a single query-to-key attention vector per layer rather than a full attention matrix, and its overhead stays small after VMIG shortens the visual sequence.

To account for scale differences across layers, we standardize the scores as
\begin{equation}
z_i^{l}
=
\frac{a_i^{l}-\mu^{l}}
{\sigma^{l}+\varepsilon},
\end{equation}
where $\mu^{l}$ and $\sigma^{l}$ are computed over the retained visual tokens.

\paragraph{Semantic Emergence Gain}
We evaluate task-conditioned token utility by combining newly emerged and absolute semantic relevance:
\begin{align}
\Delta_i
&=
\operatorname{Norm}\left(z_i^{n}-z_i^{r}\right), \\
\Omega_i
&=
\operatorname{Norm}\left(z_i^{n}\right), \\
G_i^{\mathrm{sem}}
&=
\Delta_i+\lambda\Omega_i,
\label{eq:seg}
\end{align}
where $\operatorname{Norm}(\cdot)$ denotes min-max normalization over visual tokens (returning $0$ when all values in the set are equal) and $\lambda$ balances the two terms.
The cross-layer gain $\Delta_i$ highlights relevance that emerges during multimodal interaction while attenuating positional patterns shared across layers, whereas $\Omega_i$ prevents tokens with a large relative jump but weak relevance at layer $n$ from being over-scored.
Tokens are ranked by $G_i^{\mathrm{sem}}$, and $\min(K_1, K_2)$ tokens are retained for subsequent layers (retaining all $K_1$ tokens if $K_1 < K_2$).

\paragraph{Deferred Semantic Contraction}
Inspired by PyramidDrop~\cite{pyramiddrop_2024}, we cache the SEG ranking after the first pruning operation and reuse it at a later layer $l_d$ for additional contraction.
This requires no new attention reconstruction or importance recomputation and thus adds negligible scoring overhead.

Overall, VMIG and SEG provide complementary selection criteria under different evidence regimes: VMIG measures whether a token brings \emph{new visual information} beyond the retained set, whereas SEG measures whether it exhibits \emph{newly emerged task relevance} during multimodal interaction.

\section{Experiments}
\label{sec:experiments}

\subsection{Experimental Settings}
\paragraph{Models, Baselines, and Benchmarks}
We evaluate \modelname{} on LLaVA-1.5-7B~\cite{llava_2023}, LLaVA-NeXT-7B~\cite{llavanext_2024}, and Qwen2.5-VL-7B~\cite{qwen_2025}.
Training-free baselines span three categories: Pre-LLM methods, including VisionZip~\cite{visionzip_2025}, MMTok~\cite{mmtok_2025}, PRUNESID~\cite{PRUNESID_2026}, and DivPrune~\cite{divprune_2025}; In-LLM methods, including SparseVLM~\cite{sparsevlm_2024} and V$^2$Drop~\cite{v2drop_2025}; and dual-stage methods, including DUET-VLM~\cite{duetvlm_2026} and VScan~\cite{vscan_2026}.
Experiments cover GQA~\cite{gqa_2019}, POPE~\cite{pope_2023}, MME~\cite{mme_2026}, TextVQA~\cite{textvqa_2019}, MMBench~\cite{mmbench_2024}, and ScienceQA~\cite{sqa_2022} under standard protocols.

\paragraph{Implementation Details}
In Stage 1 (VMIG), the retained token count $K_1$ adapts per sample via pool stopping thresholds $(\epsilon_s,\epsilon_{ns})$.
In Stage 2 (SEG), $K_2$ denotes the post-SEG retention budget matched to baseline budgets, and deferred semantic contraction later reduces the sequence to $K_2/2$.
Main comparison tables evaluate methods under matched post-SEG budgets $K_2$ (or per-sample retention ratios for Qwen2.5-VL-7B).
The reference, semantic-emergence, and deferred-contraction layers are set to $(10,14,24)$ for LLaVA-1.5-7B and LLaVA-NeXT-7B, and $(15,19,22)$ for Qwen2.5-VL-7B based on attention analysis without tuning on evaluation benchmarks.
Throughout our experiments, we set $\rho=0.7$, $\tau=0.1$, and $\lambda=0.5$, using CLS-to-patch attention for LLaVA backbones and feature $L_2$ norm for Qwen2.5-VL-7B. Baseline results are primarily collected from prior published papers, with missing entries reproduced using their official implementations. For overall comparison, the reported Avg.\ score is computed as the mean percentage of unpruned full-token performance retained across all evaluated benchmarks. All evaluations use deterministic decoding with batch size $1$ on a single NVIDIA A100 40GB GPU.
Detailed threshold pairs $(\epsilon_s,\epsilon_{ns})$ and mean VMIG token counts are reported in the Appendix.

\subsection{Main Results}
\begin{table*}[t]
\centering
\small

\renewcommand{\arraystretch}{0.85} 
\setlength{\extrarowheight}{0.8pt}
\setlength{\tabcolsep}{7pt} 
\label{tab:mllm_benchmark_rst}
\begin{tabular}{l | c | cccccc | c}
\toprule
\textbf{Method} & \textbf{Type} & \textbf{~GQA~} & \textbf{~POPE~} & \textbf{~MME~} & \textbf{TextVQA} & \textbf{MMB-EN} & \textbf{ScienceQA} & \textbf{Avg.}\\
\midrule

\multicolumn{9}{c}{\textbf{All 576 Tokens (100\%)}}\\
\addlinespace[2pt]\hline\addlinespace[2pt]

LLaVA-1.5-7B & - & 61.9 & 85.9 & 1862 & 58.2 & 64.7 & 69.5 & 100\%\\
\midrule

\multicolumn{9}{c}{\textbf{Retain 128 Tokens ($\downarrow$\:\text{77.8\%})}}\\
\addlinespace[2pt]\hline\addlinespace[2pt]

MMTok \scriptsize(ICLR26)& Pre-LLM & 59.3 & 86.3 & 1779 & 57.0 & 62.3 & 68.8 & 97.5\% \\
PRUNESID \scriptsize(ICLR26)& Pre-LLM & 58.9 & 86.9 & 1760 & 55.1 & 62.6 & 68.8 & 96.9\% \\
SparseVLM \scriptsize(ICML25) & In-LLM & 57.3 & 83.1 & 1761 & 56.3 & 62.6 & 69.0 & 96.1\% \\
V$^2$Drop \scriptsize(CVPR26)& In-LLM & 56.3 & 80.9 & 1712 & 53.8 & 61.8 & 68.8 & 94.0\% \\
DUET-VLM \scriptsize(CVPR26)& Dual-stage & 59.0 & 85.9 & 1767 & 57.8 & 62.6 & 70.2 & 97.9\% \\
VScan \scriptsize(TMLR26)& Dual-stage & 59.8 & 86.1 & 1792 & 57.3 & 63.0 & 68.9 & 98.0\% \\
\textbf{\modelname{}} & Dual-stage & 60.2 & 86.7 & 1807 & 57.5 & 62.8 & 68.7 & \textbf{98.4\%} \\
\midrule

\multicolumn{9}{c}{\textbf{Retain 64 Tokens ($\downarrow$\:\text{88.9\%})}}\\
\addlinespace[2pt]\hline\addlinespace[2pt]

MMTok \scriptsize(ICLR26)& Pre-LLM & 58.3 & 85.8 & 1715 & 56.0 & 61.2 & 69.2 & 96.1\% \\
PRUNESID \scriptsize(ICLR26)& Pre-LLM & 57.2 & 84.1 & 1734 & 54.2 & 59.7 & 68.1 & 94.5\% \\
SparseVLM \scriptsize (ICML25) & In-LLM & 52.0 & 69.7 & 1561 & 52.1 & 58.3 & 69.2 & 88.0\% \\
V$^2$Drop \scriptsize(CVPR26)& In-LLM & 50.5 & 75.1 & 1470 & 51.8 & 55.2 & 68.9 & 86.9\% \\
DUET-VLM \scriptsize(CVPR26)& Dual-stage & 56.7 & 82.5 & 1751 & 56.4 & 61.3 & 68.3 & 95.3\% \\
VScan \scriptsize(TMLR26)& Dual-stage & 58.3 & 85.0 & 1698 & 55.6 & 62.1 & 69.1 & 95.9\% \\
\textbf{\modelname{}} & Dual-stage & 59.7 & 86.8 & 1752 & 56.9 & 61.5 & 68.5 & \textbf{97.2\%} \\
\midrule

\multicolumn{9}{c}{\textbf{Retain 32 Tokens ($\downarrow$\:\text{94.4\%})}}\\
\addlinespace[2pt]\hline\addlinespace[2pt]

MMTok \scriptsize(ICLR26)& Pre-LLM & 56.0 & 83.0 & 1625 & 54.9 & 58.6 & 69.0 & 93.1\% \\
PRUNESID \scriptsize(ICLR26)& Pre-LLM & 54.6 & 82.3 & 1609 & 35.2 & 56.8 & 64.6 & 85.3\% \\
SparseVLM \scriptsize (ICML25) & In-LLM & 48.3 & 67.9 & 1290 & 46.1 & 51.4 & 57.3 & 77.9\% \\
DUET-VLM \scriptsize(CVPR26)& Dual-stage & 56.0 & 79.1 & 1700 & 55.6 & 60.6 & 68.7 & 93.6\% \\
VScan \scriptsize(TMLR26)& Dual-stage & 54.9 & 80.0 & 1665 & 53.8 & 56.1 & 68.9 & 91.6\% \\
\textbf{\modelname{}} & Dual-stage & 59.0 & 85.9 & 1714 & 56.4 & 60.0 & 69.4 & \textbf{96.1\%} \\
\bottomrule
\end{tabular}
\caption{Performance comparison of different pruning methods on LLaVA-1.5-7B across various benchmarks.}
\label{tab:llava-1.5}
\end{table*}
\begin{table}[t]
\centering
\small
\renewcommand{\arraystretch}{0.85} 
\setlength{\extrarowheight}{0.8pt} 
\setlength{\tabcolsep}{3.5pt} 

\label{tab:mllm_benchmark_rst}
\begin{tabular}{l|cccc|c}
\toprule
\textbf{Method} & \textbf{GQA} & \textbf{POPE} & \textbf{MME} & \textbf{TextVQA} & \textbf{Avg.}\\
\midrule

\multicolumn{6}{c}{\textbf{Upper Bound, 2880 Tokens (100\%)}}\\
\addlinespace[2pt]\hline\addlinespace[2pt]

LLaVA-NeXT-7B & 64.2 & 86.4 & 1842 & 61.3 & 100\%\\
\midrule

\multicolumn{6}{c}{\textbf{Retain 320 Tokens ($\downarrow$\:\text{88.9\%})}}\\
\addlinespace[2pt]\hline\addlinespace[2pt]

MMTok & 61.0 & 85.8 & 1799 & 56.9 & 96.2\% \\
PRUNESID & 60.5 & 83.1 & 1754 & 51.2 & 92.3\% \\
SparseVLM & 57.7 & 76.9 & 1694 & 55.9 & 90.5\% \\
DUET-VLM & 60.2 & 85.0 & 1772 & 57.9 & 95.7\% \\
VScan & 61.6 & 84.8 & 1784 & 59.2 & 96.9\% \\
\textbf{\modelname{}} & 61.9 & 85.5 & 1821 & 60.0 & \textbf{98.0\%} \\
\midrule

\multicolumn{6}{c}{\textbf{Retain 160 Tokens ($\downarrow$\:\text{94.4\%})}}\\
\addlinespace[2pt]\hline\addlinespace[2pt]

MMTok & 60.1 & 83.9 & 1715 & 54.2 & 93.1\% \\
PRUNESID & 58.9 & 76.9 & 1704 & 46.3 & 87.2\% \\
SparseVLM & 51.2 & 77.7 & 1542 & 46.4 & 82.3\% \\
DUET-VLM & 57.6 & 80.6 & 1670 & 56.7 & 91.5\% \\
VScan & 58.6 & 81.4 & 1652 & 56.5 & 91.8\% \\
\textbf{\modelname{}} & 60.3 & 83.2 & 1751 & 58.5 & \textbf{95.2\%} \\
\bottomrule
\end{tabular}
\caption{Performance comparison of different pruning methods on LLaVA-NeXT-7B across various benchmarks.}
\label{tab:llava-next}
\end{table}
\begin{table}[t]
\centering
\small
\renewcommand{\arraystretch}{0.85} 
\setlength{\extrarowheight}{0.8pt} 
\setlength{\tabcolsep}{3.5pt} 

\label{tab:mllm_benchmark_rst}
\begin{tabular}{l |cccc | c}
\toprule
\textbf{Method} & \textbf{GQA} & \textbf{POPE} & \textbf{MME} & \textbf{TextVQA} & \textbf{Avg.}\\
\midrule

\multicolumn{6}{c}{\textbf{Upper Bound, 2048 Tokens (100\%)}}\\
\addlinespace[2pt]\hline\addlinespace[2pt]

Qwen2.5-VL-7B & 60.5 & 86.2 & 2327 & 77.7 & 100\%\\
\midrule

\multicolumn{6}{c}{\textbf{Retain 20\% (Per Sample)}}\\
\addlinespace[2pt]\hline\addlinespace[2pt]

VisionZip & 56.8 & 83.4 & 2174 & 70.4 & 93.7\% \\
DivPrune & 56.7 & 80.6 & 2163 & 65.9 & 91.2\% \\
MMTok & 58.1 & 82.4 & 2217 & 70.5 & 94.4\% \\
DUET-VLM & 58.7 & 85.4 & 2295 & 68.5 & 95.7\% \\
\textbf{\modelname{}} & 59.4 & 85.7 & 2301 & 69.9 & \textbf{96.6\%} \\
\midrule

\multicolumn{6}{c}{\textbf{Retain 10\% (Per Sample)}}\\
\addlinespace[2pt]\hline\addlinespace[2pt]

VisionZip & 52.5 & 78.9 & 2003 & 63.8 & 86.6\% \\
DivPrune & 53.4 & 75.0 & 1957 & 59.6 & 84.0\% \\
MMTok & 55.1 & 78.8 & 2051 & 63.9 & 88.2\% \\
DUET-VLM & 56.6 & 83.5 & 2193 & 64.6 & 92.0\% \\
\textbf{\modelname{}} & 58.3 & 85.2 & 2207 & 66.3 & \textbf{93.9\%} \\
\bottomrule
\end{tabular}
\caption{Performance comparison of different pruning methods on Qwen2.5-VL-7B across various benchmarks.}
\label{tab:qwen-2.5}
\end{table}
\paragraph{Results on LLaVA-1.5-7B}
As shown in~\Cref{tab:llava-1.5}, \modelname{} achieves the highest average performance across all token budgets, retaining $98.4\%$, $97.2\%$, and $96.1\%$ of the unpruned performance with 128, 64, and 32 tokens and outperforming the strongest baselines by $0.4$, $1.1$, and $2.5$ percentage points, respectively.

\paragraph{Results on LLaVA-NeXT-7B}
Under the AnyRes setting, the budgets in~\Cref{tab:llava-next} correspond to total tokens retained across all image crops. \modelname{} preserves $98.0\%$ and $95.2\%$ of the unpruned performance at $320$ and $160$ tokens, respectively, with notable gains on MME and TextVQA, confirming its effectiveness on variable-length, high-resolution inputs.

\paragraph{Results on Qwen2.5-VL-7B}
Following MMTok~\cite{mmtok_2025}, we adopt per-sample retention ratios for dynamic-resolution inputs. As reported in~\Cref{tab:qwen-2.5}, \modelname{} ranks first in average performance at both $20\%$ and $10\%$ retention, preserving $96.6\%$ and $93.9\%$ of the unpruned baseline while confirming seamless compatibility with $L_2$-norm saliency on vision encoders without a CLS token.

Overall, the performance margin of \modelname{} widens under tighter token budgets, underscoring the value of pairing adaptive visual redundancy reduction with query-conditioned semantic refinement.

\subsection{Ablation Study}
All ablation studies are conducted on LLaVA-1.5-7B.

\paragraph{Ablation on VMIG Components}
\Cref{tab:vmig_ablation} ablates VMIG at $K_2=32$, comparing Full VMIG with $(\epsilon_s,\epsilon_{ns})=(0.0050,0.8)$ ($K_1 \approx 92$) against fixed-budget variants ($K_1=92$). Full VMIG leads on GQA and MME; removing adaptive stopping (\emph{w/o Adaptive}) and pool partitioning (\emph{w/o Split}) progressively degrades accuracy, validating both designs. Marginal gain also outperforms saliency alone, which selects redundant clusters, while combining both best balances importance and diversity.
\begin{table}[t]
\centering
\small

\renewcommand{\arraystretch}{0.90}
\setlength{\extrarowheight}{0.8pt}
\setlength{\tabcolsep}{3.5pt}

\begin{tabular}{@{}l|cccc|cc@{}}
\toprule
\textbf{Variant}
& \textbf{Adapt.}
& \textbf{Split}
& \textbf{Sal.}
& \textbf{MG}
& \textbf{GQA}
& \textbf{MME}
\\
\midrule
Full VMIG & \checkmark & \checkmark & \checkmark & \checkmark & 59.0 & 1714 \\
w/o Adaptive & -- & \checkmark & \checkmark & \checkmark & 58.8 & 1703 \\
w/o Split & -- & -- & \checkmark & \checkmark & 58.4 & 1695 \\
Saliency only & -- & -- & \checkmark & -- & 56.8 & 1687 \\
MG only & -- & -- & -- & \checkmark & 58.2 & 1689 \\
\bottomrule
\end{tabular}

\caption{Ablation of VMIG at $K_2=32$, evaluating adaptive stopping (\textbf{Adapt.}), pool partitioning (\textbf{Split}), saliency (\textbf{Sal.}), and marginal gain (\textbf{MG}).}
\label{tab:vmig_ablation}
\end{table}

\paragraph{Ablation on SEG Components}
\Cref{tab:seg_ablation} evaluates the two SEG terms under the same $(\epsilon_s,\epsilon_{ns})=(0.0050,0.8)$ and $K_2=32$ setting. Either $\Delta_i$ or $\Omega_i$ alone works well, with $\Omega_i$ slightly ahead, while combining both reaches the best scores. This confirms that cross-layer emergence and absolute semantic relevance provide complementary cues for query-relevant token selection.
\begin{table}[t]
\centering
\small

\renewcommand{\arraystretch}{0.90}
\setlength{\extrarowheight}{0.8pt}
\setlength{\tabcolsep}{5pt}

\begin{tabular}{@{}l|cc|cc@{}}
\toprule
\textbf{Variant}
& \textbf{Emergence}
& \textbf{Relevance}
& \textbf{GQA}
& \textbf{MME}
\\
& $\Delta_i$
& $\Omega_i$
&
&
\\
\midrule
Full SEG & \checkmark & \checkmark & 59.0 & 1714 \\
Emergence only & \checkmark & -- & 58.6 & 1707 \\
Relevance only & -- & \checkmark & 58.8 & 1711 \\
\bottomrule
\end{tabular}

\caption{Ablation of Semantic Emergence Gain (SEG) at $K_2=32$, evaluating cross-layer emergence $\Delta_i$ and absolute relevance $\Omega_i$.}
\label{tab:seg_ablation}
\end{table}
\begin{table}[t]
\centering
\small

\renewcommand{\arraystretch}{0.85}
\setlength{\extrarowheight}{0.8pt}
\setlength{\tabcolsep}{5pt}

\label{tab:efficiency_comparison}

\begin{tabular}{l|cccc}
\toprule
\textbf{Setting} 
& \textbf{Latency (ms)}
& \textbf{TFLOPs}
& \textbf{GPU Memory}
& \textbf{POPE}
\\
\midrule
Base & 255 & 32.65 & 16.44 & 86.4 \\
160  & 157 & 5.41  & 14.63 & 83.2 \\
80   & 132 & 4.54  & 14.63 & 81.5\\

\bottomrule
\end{tabular}

\caption{Efficiency comparison on LLaVA-NeXT-7B with different budget $K_2$. GPU Memory: GB.}
\label{tab:efficiency_comparison}

\end{table}

\begin{figure}[t]
    \centering
    \includegraphics[width=\linewidth]{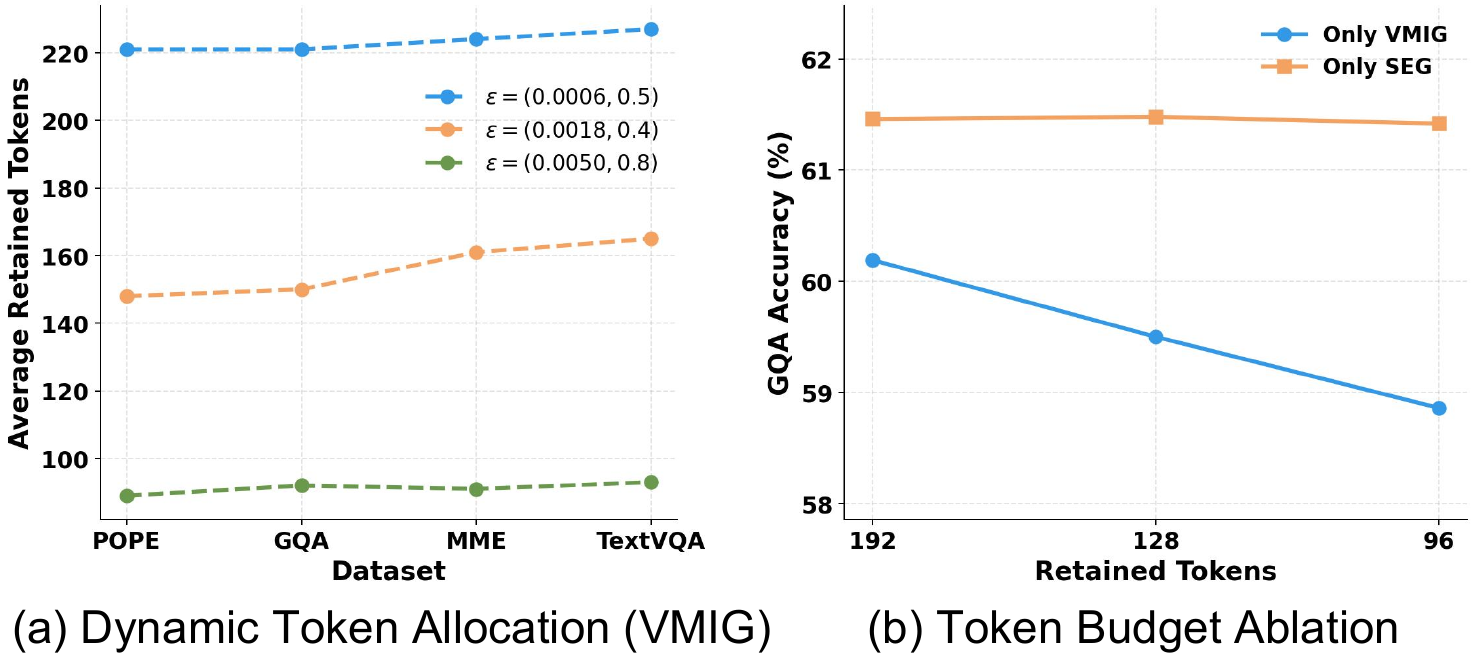}
    \caption{Ablations of adaptive allocation and pruning stages. (a) VMIG provides controllable and cross-dataset-consistent token counts. (b) SEG is more robust under aggressive pruning.}
    \label{fig:buget ablation}
\end{figure}

\paragraph{Controllability and Cross-Dataset Consistency}
As shown in~\Cref{fig:buget ablation}(a), different $(\epsilon_s,\epsilon_{ns})$ pairs yield clearly separated retained-token levels while remaining consistent across datasets. The slightly higher counts on TextVQA reflect its stronger demand for fine-grained textual evidence.

\paragraph{Complementarity of VMIG and SEG}
Under matched token budgets,~\Cref{fig:buget ablation}(b) shows that VMIG-only accuracy declines noticeably as retained tokens drop from $192$ to $96$, whereas SEG-only remains stable across compression levels. Because VMIG relies solely on unimodal visual cues without access to the user query, it effectively filters broad spatial redundancy at moderate budgets but risks discarding subtle, query-critical regions under aggressive pruning. Conversely, SEG leverages cross-modal semantics emerging inside the LLM to pinpoint task-relevant evidence, confirming that combining both stages unites early compute savings with high-precision semantic retention.
\begin{figure}[!t]
    \centering
    \includegraphics[width=\linewidth]{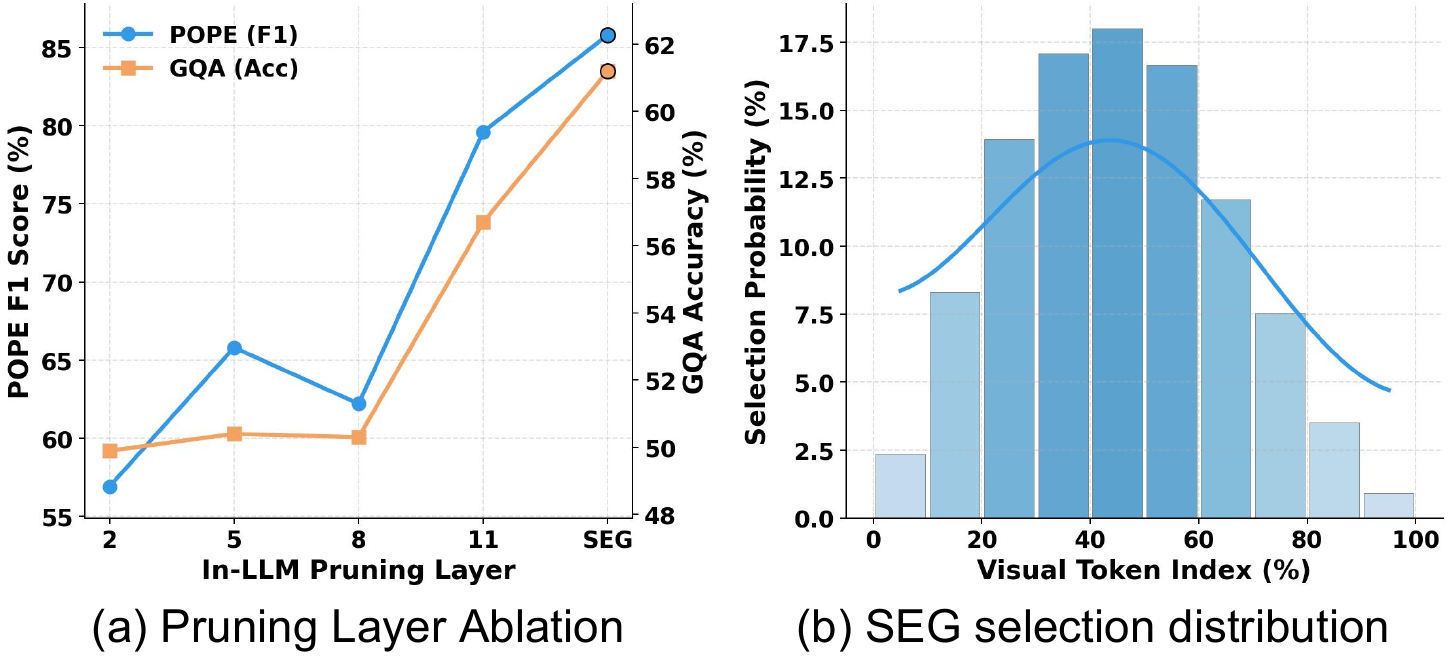}
    \caption{Analysis of semantic pruning. (a) Comparison with fixed-layer pruning at different depths. (b) SEG selections are distributed across the visual sequence, showing less concentration near later positions.}
    \label{fig:SEG ablation}
\end{figure}

\paragraph{Pruning Location and Positional Effects}
We evaluate In-LLM pruning depths by retaining $32$ visual tokens at fixed layers $L\in\{2,5,8,11\}$. As shown in~\Cref{fig:SEG ablation}(a), deeper pruning improves POPE F1 and GQA accuracy, while SEG performs best by exploiting cross-layer semantic emergence. \Cref{fig:SEG ablation}(b) further indicates that the $64$ tokens selected by SEG are distributed across the visual sequence rather than clustered near later positions, reflecting attenuated positional bias in last-token attention.

\subsection{Efficiency Analysis}
Table~\ref{tab:efficiency_comparison} shows efficiency and accuracy on LLaVA-NeXT-7B across post-SEG budgets $K_2$. At $K_2=160$, \modelname{} cuts latency from $255$ to $157$\,ms ($38.4\%$), TFLOPs from $32.65$ to $5.41$ ($83.4\%$), and GPU memory by $1.81$\,GB with a $3.2$-point drop on POPE; lowering $K_2$ to $80$ reaches $48.2\%$ latency and $86.1\%$ TFLOPs reductions with a larger accuracy drop. These results show a favorable efficiency--accuracy trade-off in this evaluated setting.

\section{Conclusion}
\label{sec:conclusion}
We present \modelname{}, a training-free framework for progressive visual token pruning in MLLMs.
Our empirical analysis reveals heterogeneous visual redundancy across samples and token pools, alongside query-conditioned semantic emergence after sufficient cross-modal interaction.
Guided by these findings, VMIG removes intrinsic visual redundancy before the LLM while adaptively determining both the count and composition of retained tokens.
Inside the LLM, SEG refines visual tokens at the semantic-emergence layer by combining cross-layer emergence with absolute task relevance, and its scores are reused at a deeper layer for further contraction without re-estimation.
Extensive experiments across three MLLMs and six benchmarks demonstrate superior accuracy--efficiency trade-offs, especially under aggressive compression, as well as substantial latency, FLOPs, and memory savings, validating the paradigm of transitioning from vision-conditioned redundancy reduction to query-conditioned semantic refinement.
\section*{Acknowledgements}
We sincerely thank the anonymous reviewers and chairs for their efforts and constructive suggestions, which have greatly helped us improve the manuscript. 
This work was supported in part by the National Natural Science Foundation of China under Grant Nos. 62606126, 62536003, and 62521006; by the Guangdong Provincial Key Laboratory of Artificial General Intelligence and Large Models (Grant No. 2026B1212010005); and by the Peng Cheng Laboratory Project (PCL2025A14).
\bibliography{aaai2027}
\newpage
\appendix
\section{Appendix}
This appendix provides supplementary analyses and experimental results supporting the main paper. Specifically, it covers four parts: (1) additional analyses of Visual Marginal Information Gain (VMIG), including stopping threshold configurations, threshold sensitivity, and sample-adaptive token allocation; (2) a quantitative analysis of semantic emergence-layer stability; (3) additional quantitative experiments evaluating \modelname{} under comparable FLOPs and on a larger backbone (LLaVA-1.5-13B); and (4) qualitative visualizations illustrating progressive two-stage token selection.

\subsection{Analyses of Visual Marginal Information Gain}
This section provides additional analyses of the Visual Marginal Information Gain (VMIG). We first report the stopping thresholds used to obtain the main results, together with the resulting average numbers of retained tokens from the salient and non-salient pools. We then examine how different threshold values affect retained token budgets and downstream performance, illustrating the sensitivity and controllability of adaptive stopping. Finally, we analyze sample-dependent token allocation across inputs.

\paragraph{Threshold Settings for Main Results}
Table~\ref{tab:vmig_threshold_settings} summarizes the VMIG stopping thresholds used for the main results. For each target Stage-2 budget $K_2$, we independently set the thresholds for the salient and non-salient pools, denoted by $(\epsilon_s,\epsilon_{ns})$. A larger threshold triggers earlier stopping and therefore retains fewer tokens. Since non-salient tokens exhibit substantially higher redundancy, $\epsilon_{ns}$ is consistently set larger than $\epsilon_s$, enabling more aggressive compression of the non-salient pool while preserving informative tokens in the salient pool. The last column reports the resulting dataset-level average allocation $(|\mathcal{S}^{s}|,|\mathcal{S}^{ns}|)$ after VMIG. For LLaVA-v1.5-7B and LLaVA-NeXT-7B, we report the average numbers of retained tokens, whereas percentages are used for Qwen2.5-VL-7B because its visual sequence length varies across inputs. As $K_2$ decreases, stricter thresholds reduce the Stage-1 token budget accordingly, while VMIG continues to allocate substantially more tokens to the salient pool than to the non-salient pool.
\begin{table}[t]
\centering
\small

\renewcommand{\arraystretch}{0.85}
\setlength{\extrarowheight}{0.8pt}
\setlength{\tabcolsep}{5pt}

\begin{tabular}{l|lcc}
\toprule
\textbf{Model}
& \textbf{Setting}
& \textbf{Thresholds}
& \textbf{Avg. Tokens}
\\
&
&
$(\epsilon_{s},\epsilon_{ns})$
&
$(|\mathcal{S}^{s}|,|\mathcal{S}^{ns}|)$
\\
\midrule

\multirow{3}{*}{LLaVA-v1.5-7B} & 
$K_2=128$ & $(\text{0.0006},\text{0.5})$ & $(\text{178},\text{40})$\\
& $K_2=64$ & $(\text{0.0018},\text{0.4})$ & $(\text{112},\text{45})$\\
& $K_2=32$ & $(\text{0.0050},\text{0.8})$ & $(\text{67},\text{19})$\\

\midrule

\multirow{2}{*}{LLaVA-NeXT-7B}
& $K_2=320$& $(\text{0.0010},\text{0.6})$& $(\text{531},\text{74})$\\
& $K_2=160$& $(\text{0.0050},\text{0.8})$& $(\text{232},\text{62})$\\
\midrule

\multirow{2}{*}{Qwen2.5-VL-7B}
& $K_2=20\%$& $(\text{0.0600},\text{0.6})$& $(\text{17\%},\text{6\%})$\\
& $K_2=10\%$& $(\text{0.2000},\text{0.9})$& $(\text{12\%},\text{4\%})$\\
\bottomrule
\end{tabular}
\caption{VMIG threshold settings $(\epsilon_{s},\epsilon_{ns})$ and the resulting average numbers of retained salient and non-salient tokens for the results reported in Tables~1--3 of the main paper. The retained-token statistics are obtained by averaging the dataset-level means over all datasets evaluated under each corresponding setting.}
\label{tab:vmig_threshold_settings}

\end{table}

\paragraph{Threshold Sensitivity and Retained Token Statistics}
We evaluate the sensitivity of VMIG to $(\epsilon_s,\epsilon_{ns})$ on LLaVA-v1.5-7B under a Stage-1-only setting with SEG disabled. As shown in Table~\ref{tab:vmig_threshold_sensitivity}, larger thresholds lead to earlier stopping and fewer retained tokens. The two thresholds also control the salient and non-salient pools independently. For example, with $\epsilon_{ns}=0.4$, increasing $\epsilon_s$ from $0.0018$ to $0.0022$ reduces the salient-token budget from $123$ to $112$ on GQA and from $124$ to $113$ on MME, while leaving the non-salient budget unchanged.

Overall, VMIG provides a smooth efficiency--performance trade-off. Moderate compression preserves competitive performance and can even remove harmful redundancy, as $(0.0006,0.5)$ achieves the best MME score of $1789$ with fewer tokens than $(0.0004,0.4)$. More aggressive thresholds further reduce the budget but gradually degrade performance.
\begin{table}[t]
\centering
\small

\renewcommand{\arraystretch}{0.85}
\setlength{\extrarowheight}{0.8pt}
\setlength{\tabcolsep}{5pt}

\begin{tabular}{c|cc|cc}
\toprule
\multirow{2}{*}{
    \textbf{Thresholds}
}
& \multicolumn{2}{c|}{\textbf{GQA}}
& \multicolumn{2}{c}{\textbf{MME}}
\\

\cmidrule(lr){2-3}
\cmidrule(lr){4-5}

$(\epsilon_s,\epsilon_{ns})$
& \textbf{Acc}
& \textbf{Avg. Tokens}
& \textbf{Acc}
& \textbf{Avg. Tokens}
\\

&
& $(|\mathcal{S}^{s}|,|\mathcal{S}^{ns}|)$
&
& $(|\mathcal{S}^{s}|,|\mathcal{S}^{ns}|)$
\\
\midrule

$(\text{0.0004},\text{0.4})$& 60.8 & $(\text{225},\text{27})$& 1778 &$(\text{215},\text{38})$\\

$(\text{0.0006},\text{0.5})$& 60.4 & $(\text{196},\text{25})$
& 1789 & $(\text{191},\text{33})$
\\

$(\text{0.0008},\text{0.6})$& 60.2 & $(\text{177},\text{23})$
& 1785 & $(\text{173},\text{27})$
\\

$(\text{0.0018},\text{0.4})$& 59.7 & $(\text{123},\text{27})$
& 1759 & $(\text{124},\text{38})$
\\

$(\text{0.0020},\text{0.4})$& 59.5 & $(\text{117},\text{27})$
& 1741 & $(\text{118},\text{38})$
\\
$(\text{0.0022},\text{0.4})$& 59.5 & $(\text{112},\text{27})$
& 1732 & $(\text{113},\text{38})$
\\
$(\text{0.0036},\text{0.8})$& 59.1 & $(\text{87},\text{17})$
& 1728 & $(\text{88},\text{17})$
\\
$(\text{0.0050},\text{0.8})$& 58.9 & $(\text{75},\text{17})$
& 1729 & $(\text{75},\text{17})$
\\
\bottomrule
\end{tabular}

\caption{
Threshold sensitivity of VMIG on GQA and MME using LLaVA-v1.5-7B. For each threshold pair $(\epsilon_s,\epsilon_{ns})$, we report the downstream performance and the average numbers of retained salient and non-salient tokens $(|\mathcal{S}^{s}|,|\mathcal{S}^{ns}|)$, computed over all samples in each dataset.
}
\label{tab:vmig_threshold_sensitivity}

\end{table}

\begin{figure}[t]
    \centering
    \includegraphics[width=\linewidth]{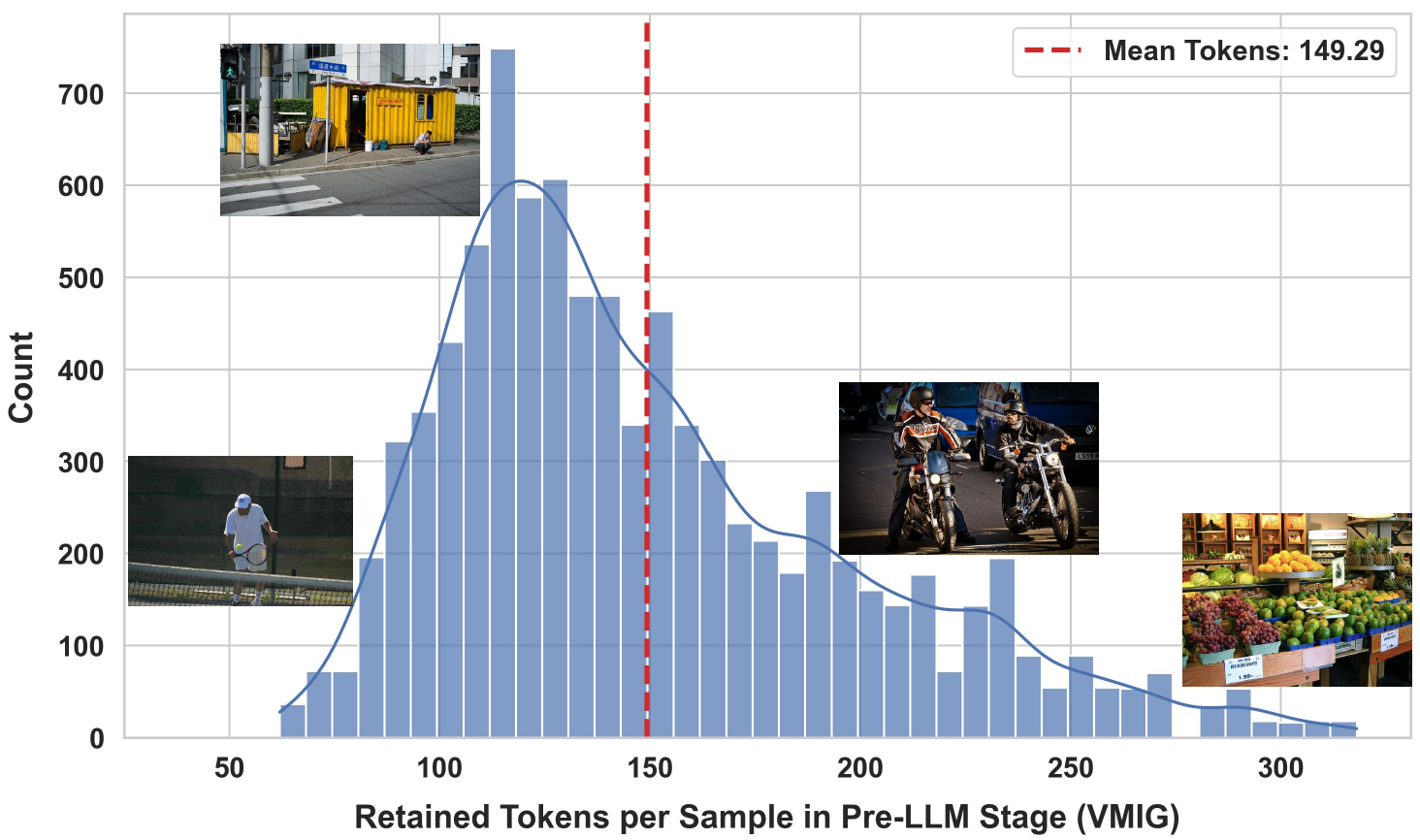}
    \caption{Distribution of sample-dependent Pre-LLM budgets on POPE. The examples illustrate inputs receiving different retention sizes.}
    \label{fig:token distribution}
\end{figure}

\paragraph{Adaptive Token Allocation}
\Cref{fig:token distribution} shows that VMIG produces diverse Pre-LLM token counts on POPE, averaging $149.29$ tokens. This distribution confirms that VMIG assigns sample-dependent $K_1$ rather than a uniform budget. The displayed examples qualitatively illustrate that visually sparse and cluttered inputs can receive different retention sizes.

\subsection{Quantitative Analysis of Emergence-Layer Stability}
\label{sec:emergence_stability}
To quantitatively verify the stability of the semantic-emergence depth observed in the main paper, we measure layer-wise visual grounding accuracy ($\text{IoU} \ge 0.3$) across intermediate layers $l \in \{11, 12, 13, 14, 15\}$ on LLaVA-1.5-7B using 500 object-existence queries derived from RefCOCO and 500 reasoning-oriented samples from Visual CoT. As summarized in Table~\ref{tab:layer_iou_stability}, grounding accuracy on RefCOCO increases from $20.4\%$ at Layer~11 to $34.0\%$ at Layer~12 and $36.2\%$ at Layer~13, peaks sharply at $55.2\%$ at Layer~14, and drops to $47.2\%$ at Layer~15. Visual CoT exhibits the same depth profile, rising from $6.8\%$ at Layer~11 to $13.0\%$ at Layer~12 and $13.6\%$ at Layer~13, reaching its maximum of $21.4\%$ at Layer~14 before declining back to $13.6\%$ at Layer~15. Despite substantial differences in query style and visual complexity across the two datasets, task-relevant visual grounding consistently peaks at Layer~14. These results confirm that the timing of semantic emergence is stable across tasks and inputs for a given backbone, supporting our choice of a model-specific fixed emergence layer ($n=14$ for LLaVA-1.5-7B) in SEG without dataset-specific tuning.
\begin{table}[t]
\centering
\small

\renewcommand{\arraystretch}{0.85} 
\setlength{\extrarowheight}{0.8pt} 
\setlength{\tabcolsep}{4.5pt} 

\begin{tabular}{l | ccccc}
\toprule
\textbf{Dataset} & \textbf{11} & \textbf{12} & \textbf{13} & \textbf{14} & \textbf{15} \\
\midrule
RefCOCO & 20.4 & 34.0 & 36.2 & \textbf{55.2} & 47.2 \\
Visual CoT & 6.8 & 13.0 & 13.6 & \textbf{21.4} & 13.6 \\
\bottomrule
\end{tabular}
\caption{Layer-wise grounding accuracy ($\text{IoU} \ge 0.3$, \%) on \modelname{} with LLaVA-1.5-7B across 500 RefCOCO-derived object-existence queries and 500 Visual CoT samples, peaking at Layer~14.}
\label{tab:layer_iou_stability}
\end{table}

\subsection{Additional Experiments}
\label{sec:additional_experiments}
This section reports additional quantitative evaluations to examine computational fairness and model-scale generalization. We first compare \modelname{} against existing pruning baselines under comparable FLOPs, and then evaluate \modelname{} on a larger backbone across multiple benchmarks.

\paragraph{Comparable-FLOPs Evaluation}
To evaluate pruning effectiveness under matched compute costs, we compare \modelname{} against prior visual token pruning methods at comparable FLOPs budgets on LLaVA-1.5-7B. Aligning overall compute overhead isolates token selection quality from differences in retained token count or per-stage cost. Across evaluated settings, \modelname{} achieves higher accuracy under similar FLOPs, showing that progressive redundancy filtering and semantic refinement preserve task-relevant visual evidence more effectively per unit of compute.
\begin{table}[t]
\centering
\small

\renewcommand{\arraystretch}{0.85} 
\setlength{\extrarowheight}{0.8pt} 
\setlength{\tabcolsep}{4.5pt} 

\begin{tabular}{l | cc | cc}
\toprule
\multirow{2}{*}{\textbf{Method}} & \multicolumn{2}{c|}{\textbf{GQA}} & \multicolumn{2}{c}{\textbf{MME}} \\
\cmidrule(lr){2-3} \cmidrule(lr){4-5}
 & \textbf{Score} & \textbf{TFLOPs} & \textbf{Score} & \textbf{TFLOPs} \\
\midrule
LLaVA-1.5-7B & 61.9 & 8.29 & 1862 & 8.40 \\
\midrule
PruneSID & 54.6 & 1.24 & 1609 & 1.35 \\
VScan & 54.9 & 1.20 & 1665 & 1.31 \\
MMTok & 56.0 & 1.24 & 1625 & 1.35 \\
DUET-VLM & 56.0 & 1.50 & 1700 & 1.61 \\
\textbf{\modelname{}} & \textbf{58.4} & 1.27 & \textbf{1729} & 1.37 \\
\bottomrule
\end{tabular}
\caption{Performance comparison on LLaVA-1.5-7B under comparable-FLOPs.}
\label{tab:comparable_flops}
\end{table}

\paragraph{Evaluation on LLaVA-1.5-13B Across Benchmarks}
To test scalability beyond 7B models, we evaluate \modelname{} on LLaVA-v1.5-13B across diverse vision-language benchmarks . Under progressive compression, \modelname{} preserves strong accuracy while substantially reducing compute cost, demonstrating that our training-free two-stage pruning strategy transfers cleanly to larger LLM backbones.
\begin{table}[t]
\centering
\small
\renewcommand{\arraystretch}{0.85} 
\setlength{\extrarowheight}{0.8pt} 
\setlength{\tabcolsep}{3.5pt} 

\label{tab:mllm_benchmark_rst}
\begin{tabular}{l|cccc|c}
\toprule
\textbf{Method} & \textbf{GQA} & \textbf{POPE} & \textbf{MME} & \textbf{TextVQA} & \textbf{Avg.}\\
\midrule

\multicolumn{6}{c}{\textbf{Upper Bound, 2880 Tokens (100\%)}}\\
\addlinespace[2pt]\hline\addlinespace[2pt]

LLaVA-1.5-13B & 63.2 & 85.9 & 1818 & 61.3 & 100\%\\
\midrule

\multicolumn{6}{c}{\textbf{Retain 128 Tokens ($\downarrow$\:\text{77.8\%})}}\\
\addlinespace[2pt]\hline\addlinespace[2pt]
VisionZip & 57.9 & 85.2 & 1743 & 58.7 & 95.6\% \\
MMTok & 59.0 & 86.2 & 1756 & 59.2 & 96.7\% \\
PRUNESID & 58.9 & 85.9 & 1811 & 57.5 & 96.7\% \\
\textbf{\modelname{}} & 60.2 & 86.5 & 1760 & 59.3 & \textbf{97.4\%} \\
\midrule

\multicolumn{6}{c}{\textbf{Retain 64 Tokens ($\downarrow$\:\text{88.9\%})}}\\
\addlinespace[2pt]\hline\addlinespace[2pt]
VisionZip & 56.2 & 76.0 & 1676 & 57.4 & 90.8\% \\
MMTok & 58.4 & 84.5 & 1763 & 58.4 & 95.8\% \\
PRUNESID & 57.8 & 82.0 & 1711 & 56.3 & 93.2\% \\
\textbf{\modelname{}} & 59.3 & 85.9 & 1765 & 59.5 & \textbf{97.0\%} \\
\bottomrule
\end{tabular}
\caption{Performance comparison of different pruning methods on LLaVA-1.5-13B across various benchmarks.}
\label{tab:llava-next}
\end{table}

\subsection{Qualitative Analysis of Progressive Token Selection}
We provide qualitative visualizations to illustrate how MIGPruner progressively refines visual evidence across its two stages. All visualizations are obtained on LLaVA-v1.5-7B, using $(\epsilon_s,\epsilon_{ns})=(0.0050,0.8)$ for VMIG and $K_2=32$ for SEG. For each example, we visualize the salient/non-salient partition
and the tokens retained by VMIG before the LLM, followed by the task-relevant tokens selected by SEG after semantic emergence. The visualizations show that VMIG removes visually redundant tokens while preserving a broad support set, whereas SEG further concentrates the retained budget on evidence relevant to the input query. We additionally report the Stage-1 token allocation for each example to illustrate how VMIG adapts its retained budget to sample-specific visual redundancy.
\begin{figure}[!t]
    \centering
    \includegraphics[width=\linewidth]{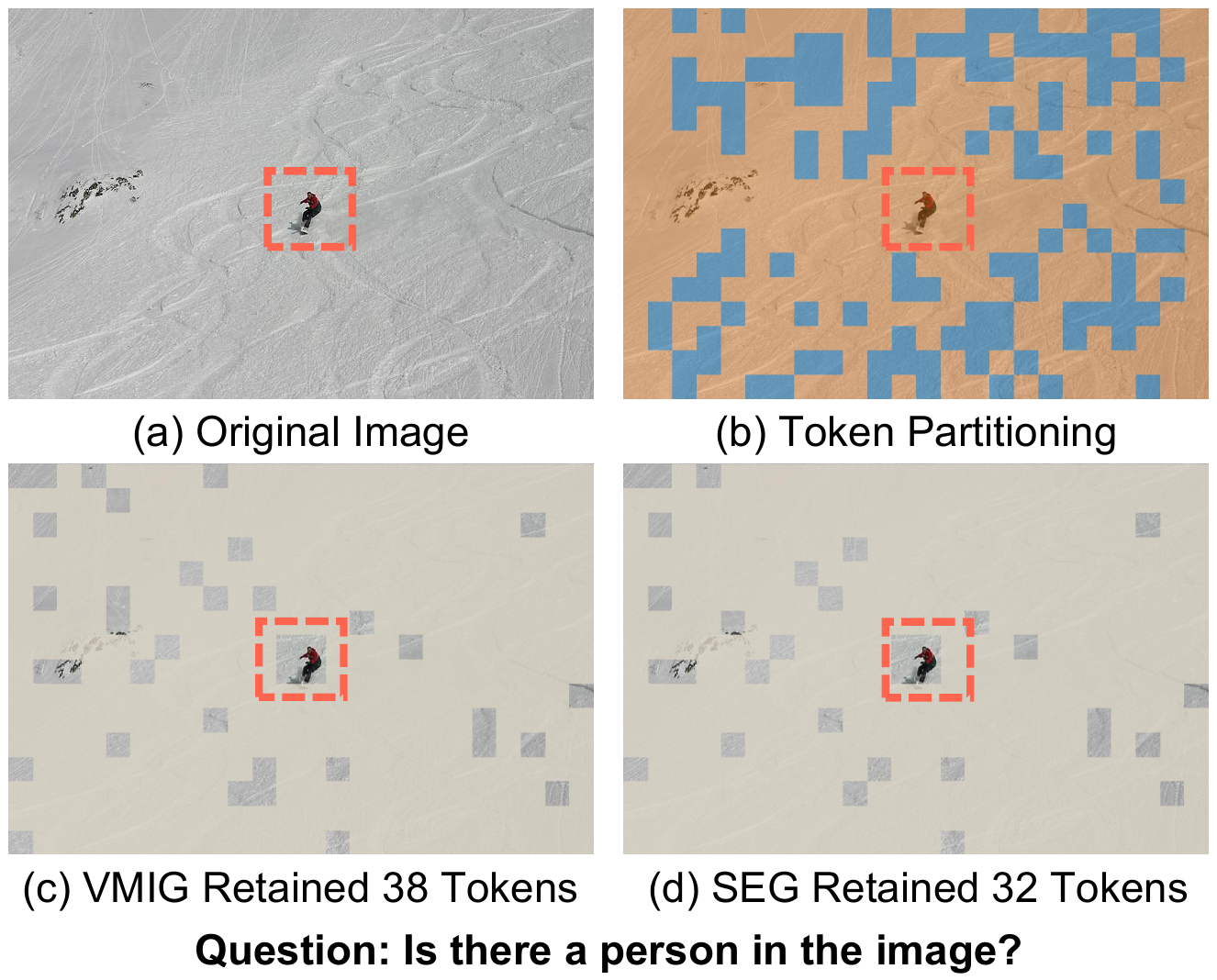}
    \caption{Progressive token selection for ``Is there a person in the image?''
(a) Original image; (b) salient/non-salient partition;
(c) 38 tokens retained by VMIG; and (d) 32 tokens selected by SEG.
VMIG preserves broad visual support, while SEG concentrates on the
distant person.}
    \label{fig:teaser}
\end{figure}
\begin{figure}[!t]
    \centering
    \includegraphics[width=\linewidth]{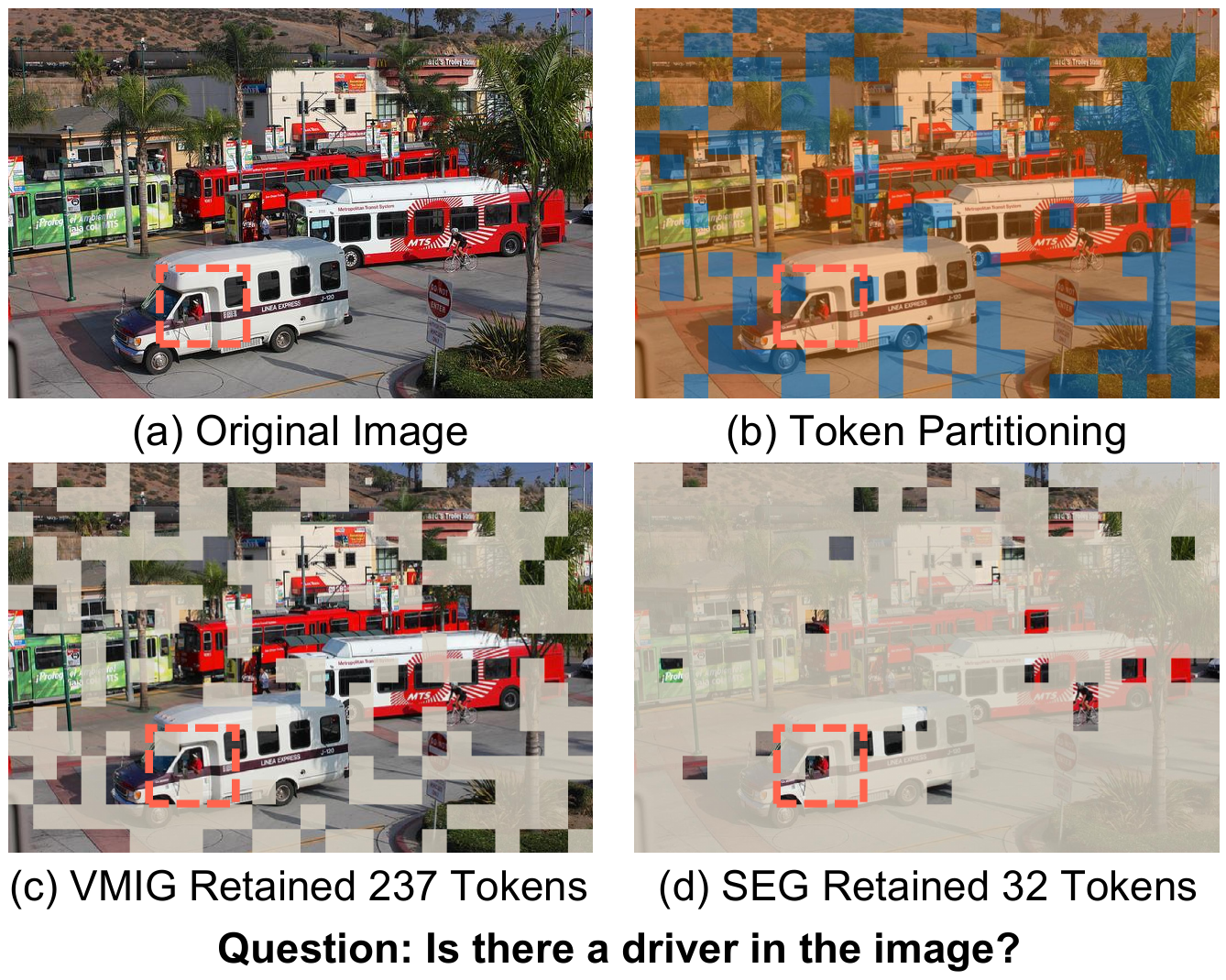}
    \caption{Progressive token selection for ``Is there a driver in the image?''
(a) Original image; (b) salient/non-salient partition;
(c) 237 tokens retained by VMIG; and (d) 32 tokens selected by SEG.
VMIG assigns a larger budget to the visually dense scene, whereas SEG
focuses on driver-related evidence.}
    \label{fig:teaser}
\end{figure}
\begin{figure}[!t]
    \centering
    \includegraphics[width=\linewidth]{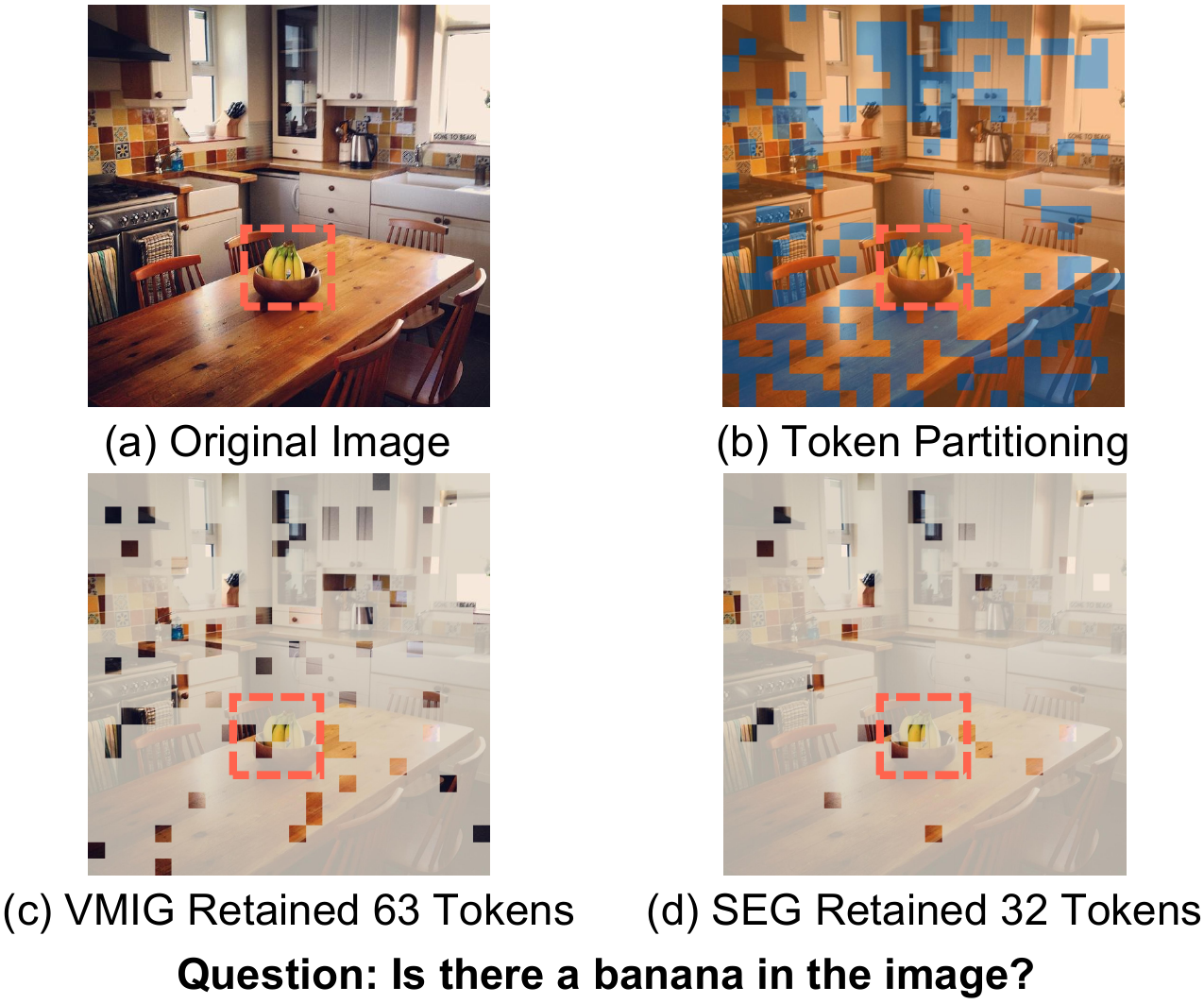}
    \caption{Progressive token selection for ``Is there a banana in the image?''
(a) Original image; (b) salient/non-salient partition;
(c) 63 tokens retained by VMIG; and (d) 32 tokens selected by SEG.
SEG concentrates the final budget around the small banana and nearby
context.}
    \label{fig:teaser}
\end{figure}
\begin{figure}[!t]
    \centering
    \includegraphics[width=\linewidth]{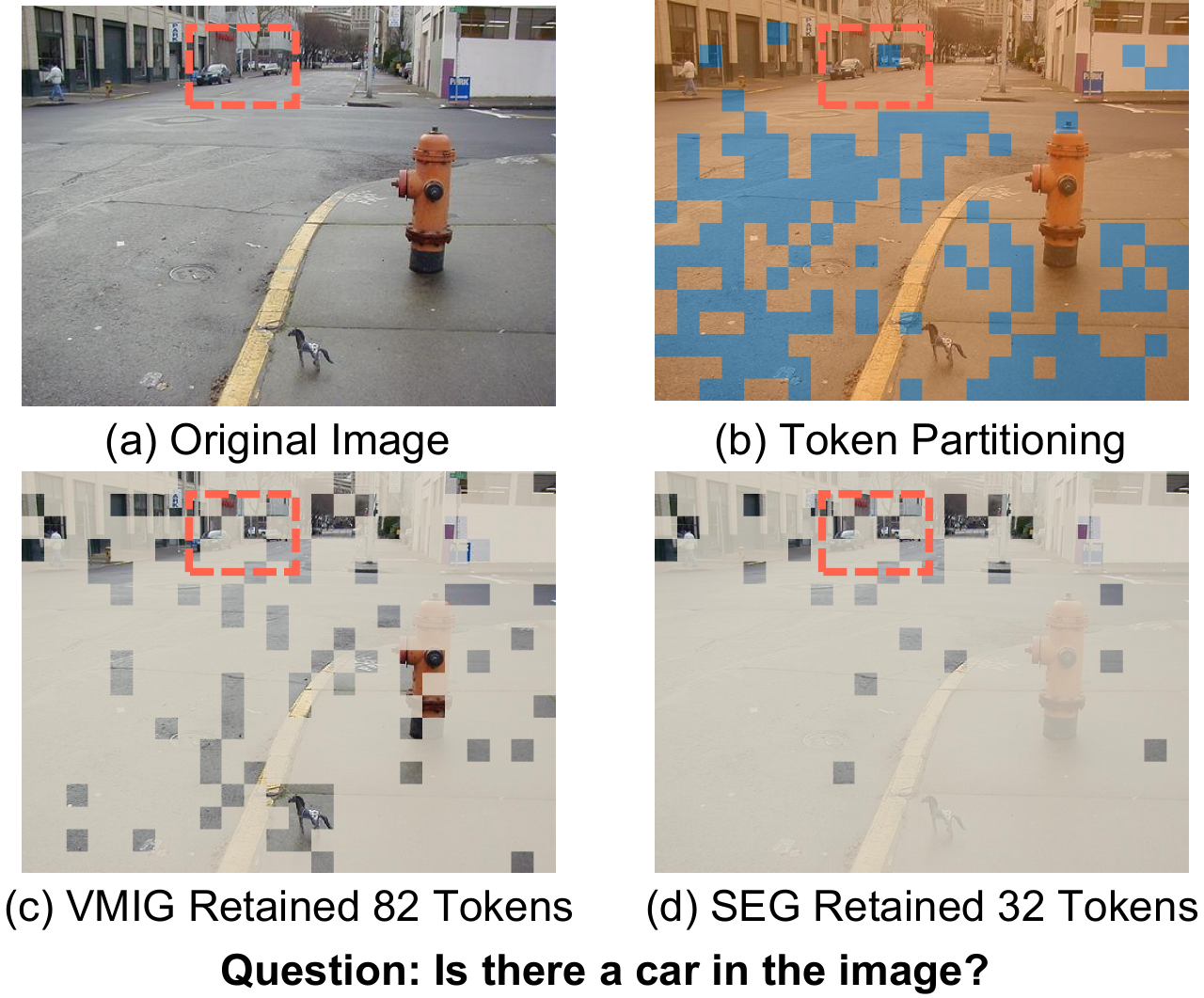}
    \caption{Progressive token selection for ``Is there a car in the image?''
(a) Original image; (b) salient/non-salient partition;
(c) 82 tokens retained by VMIG; and (d) 32 tokens selected by SEG.
SEG focuses the final budget on the distant car and supporting road
context.}
    \label{fig:teaser}
\end{figure}
\end{document}